\documentclass{article}
\usepackage[final,main]{neurips_2026}

\usepackage{amsthm}
\usepackage{amsmath}
\usepackage{amsfonts}
\usepackage{xcolor}
\usepackage{natbib}
\usepackage[ruled,vlined,linesnumbered]{algorithm2e}
\usepackage{graphicx}
\usepackage{hyperref}
\usepackage{bbm}
\usepackage{comment}
\usepackage{pifont}
\usepackage{wrapfig}

\newtheorem{theorem}{Theorem}
\newtheorem{assumption}{Assumption}

\newtheorem{definition}{Definition}
\newtheorem{lemma}{Lemma}

\newtheorem{remark}{Remark}

\def\norm#1{{\left\|#1\right\|}}

\def\M{\mathcal{M}}

\def\L{\mathcal{L}}
\def\E{\mathbb{E}}

\def\x{\mathsf{x}}
\def\v{\mathsf{v}}
\def\t{\mathsf{t}}
\def\r{\mathsf{r}}
\def\h{\mathsf{h}}
\def\N{\mathsf{N}}

\def\MREI{{\operatorname{MREI}}}
\def\Unif{{\operatorname{Unif}}}
\def\mug{{d\mu_g}}   % Riemannian volume measure on M
\def\muL{{d\mu_L}}   % Liouville measure on TM

\title{Enabling Denoising Score Matching Type Training for Manifold Diffusion Model via Momentum and Splitting}

\author{%
  Lingkai Kong \qquad Yuchen Zhu \qquad Molei Tao \\
  Georgia Institute of Technology \\
  \texttt{lkong75@gatech.edu, yzhu738@gatech.edu, mtao@gatech.edu}
}
\begin{document}
\maketitle

\vspace{-0.3cm}
\begin{abstract}
    \vspace{-0.3cm}
Denoising score matching (DSM) is the cornerstone of scalable diffusion model training. However, DSM becomes inapplicable on curved manifolds: the curved geometry makes the forward diffusion process nonlinear and the transition kernel is no longer tractable. Existing approaches therefore revert to implicit score matching (ISM) with expensive Brownian simulation, approximate the intractable heat kernel, or bypass the transition kernel altogether via flow matching with the logarithm map, each incurring significant computational cost or approximation error on general manifolds. We propose \emph{splitting diffusion}, a new framework that restores DSM-like training on general Riemannian manifolds by replacing the intractable Brownian forward process with a splitting scheme that alternates two steps: (1) an Ornstein-Uhlenbeck velocity update in the tangent space, whose transition kernel has a closed-form solution; (2) a deterministic geodesic transport step. This splitting yields a fully tractable transition kernel locally, enabling DSM-style training while requiring only the exponential map as a geometric oracle. The effectiveness of splitting diffusion is demonstrated on complicated manifolds and high-dimensional data. Code is available at \url{https://github.com/konglk1203/SplittingDiffusion}.
\end{abstract}

\vspace{-4mm}

\section{Introduction}
\vspace{-2mm}
\label{sec_introduction}
Generative models are important in machine learning, and generative models on Riemannian manifolds arise in applications such as molecular modeling \citep{jing2022torsional, corso2023diffdock, yim2023se3, wu2024foldingdiff}, robotics \citep{urain2023se3dif}, crystallographic structure elucidation \citep{cheng2024stiefel}, and quantum computing \citep{zhu2024trivialized}. By a generative model on a manifold, we mean a model that learns a probability distribution supported on a Riemannian manifold $\M$ from manifold-valued data. Score-based generative modeling by continuous-time diffusion has achieved remarkable results in Euclidean spaces \citep{sohl2015deep, ho2020denoising, song2020score, rombach2022ldm, saharia2022imagen}. However, directly extending these methods to curved manifolds faces practical and theoretical obstacles. On a general manifold the forward diffusion (e.g., kinetic Langevin-type dynamics) involves geometric terms, and one of the main challenges is the absence of a tractable Brownian transition kernel, which makes simulation-free denoising score matching (DSM) \citep{vincent2011connection, song2020score} analytically intractable. Although there is also the approach of implicit score matching (ISM) \citep{hyvarinen2005estimation}, DSM in general leads to much better scalability to high dimension; moreover, ISM on a manifold is also nontrivial due to the general intractability of exactly implementing Brownian motion \citep{de2022riemannian}. More details will be discussed in Sec. \ref{sec_difficulties}.

\vspace{-0.3cm}
\paragraph{Score-based diffusion on Riemannian manifolds.}
RSGM \citep{de2022riemannian} either simulates Brownian motion and trains with ISM via the Hutchinson trace estimator \citep{song2020sliced}, or approximates the heat kernel of the Laplace-Beltrami operator for DSM; both are expensive, the former slow and high-variance, the latter limited to symmetric spaces (spheres, hyperbolic spaces) by truncation error. RDM \citep{huang2022riemannian} and SRDM \citep{lou2023scaling} improve the heat-kernel route's scalability but remain limited to manifolds with an efficient kernel expansion. RDM$_\text{mix}$ \citep{jo2024riemannian} avoids heat-kernel estimation via a mixture of bridge processes, but still requires simulating them during training.

\paragraph{Flow matching on manifolds.}
A complementary line bypasses the SDE via flow matching. RFM \citep{chen2023flow} generalizes conditional flow matching to manifolds and is simulation-free, but its conditional vector fields use the logarithm map, which is expensive and non-unique near cut loci. Stiefel Flow Matching \citep{cheng2024stiefel} applies equivariant optimal-transport flow matching specifically to the Stiefel manifold. All such methods fundamentally rely on the logarithm map.

\paragraph{Momentum approaches.}
Augmenting diffusion with an auxiliary momentum variable is well-established in Euclidean space~\citep{dockhorn2022score, chen2023deep, blessing2025underdamped}. On Lie groups, TDM \citep{zhu2024trivialized} introduces trivialized momentum, which is Euclidean, for greatly improved accuracy, but training is still based on ISM in general.

\paragraph{Structure-specific generative models.}
Many works exploit a particular target manifold's symmetry: FrameDiff \citep{yim2023se3} models protein backbones on $\mathrm{SE}(3)$; FoldingDiff \citep{wu2024foldingdiff} and Torsional Diffusion \citep{jing2022torsional} exploit torus structure; DiffDock \citep{corso2023diffdock} and SE(3)-DiffusionFields \citep{urain2023se3dif} target $\mathrm{SE}(3)$.

A comparison of these approaches is summarized in Table~\ref{tab:comparison}.

\begin{table}[h]
\centering
\label{tab:comparison}
\resizebox{\textwidth}{!}{
\begin{tabular}{l|l|c|c|l}
\hline
Method & Manifold scope & Momentum & Kernel-free & Key oracle required \\
\hline
RSGM \citep{de2022riemannian}        & General                & \ding{55} & \ding{55} & BM simulation / heat kernel \\
RDM \citep{huang2022riemannian}; SRDM \citep{lou2023scaling} & General & \ding{55} & \ding{55} & Heat kernel approximation \\
RDM$_\text{mix}$ \citep{jo2024riemannian} & General            & \ding{55} & \ding{51} & Bridge process simulation \\
TDM \citep{zhu2024trivialized}       & Lie groups only        & \ding{51} & \ding{51} & Exponential map \\
FrameDiff \citep{yim2023se3}         & Lie group SE(3) only             & \ding{55} & \ding{55} & SE(3) kernel approx. \\
\hline
Riemannian FM \citep{chen2023flow}   & General                & \ding{55} & \ding{51} & Log \& Exponential maps \\
Stiefel FM \citep{cheng2024stiefel}  & Stiefel only           & \ding{55} & \ding{51} & Log \& Exponential maps \\
\hline
\textbf{Splitting Diffusion (ours)}  & \textbf{General}       & \ding{51} & \ding{51} & \textbf{Exponential map only} \\
\hline
\end{tabular}
}
\caption{Comparison of generative models on Riemannian manifolds. ``Kernel-free'' means the method does not require approximating or simulating the Brownian motion transition kernel.}
\end{table}

In this work, we propose splitting diffusion, a diffusion-model framework that can be applied to general Riemannian manifolds while using only the exponential map as an oracle. By lifting the dynamics to the tangent bundle, we design a forward process that alternates closed-form stochastic momentum updates and a deterministic geodesic transport, so score matching happens in the Euclidean tangent fiber rather than on the curved manifold, bypassing the intractable Brownian transition kernel and scaling to manifolds with complicated geometry, including cut loci and varying curvature. However, we currently do not handle manifolds with boundaries or cases where the manifold structure is unknown and must be learned from data.

\section{Why is DSM difficult for manifold-Langevin based diffusion models}
\vspace{-3mm}
\label{sec_difficulties}
Given a smooth, connected Riemannian manifold $(\M,g)$, the Langevin dynamics is given by the SDE
\begin{equation}
\label{eqn_forward_sde_momentumless}
    dx=-\nabla U(x)dt+\sqrt{2} dW_t
\end{equation}
where $U(x)$ denotes the potential energy function and $W_t$ is Brownian motion on the manifold \citep{hsu2002stochastic}. As in the Euclidean case, the SDE converges to an invariant distribution as $t\to\infty$ (Sec.~\ref{sec_details_langevin_momentumless}), but on a general manifold the transition density is hard to simulate or estimate due to the manifold's non-linearity. The backward SDE corresponding to Eq. \eqref{eqn_forward_sde_momentumless} is given by
\begin{equation}
\label{eqn_backward_sde_momentumless}
    dx=\nabla U(x)dt + 2\nabla \log p_{T-t}(x) dt + \sqrt{2}dW_t
\end{equation}
One of the most popular methods for diffusion models is DSM, whose training objective is given by
\begin{equation}
\label{eqn_dsm_momentumless}
    \mathcal{L}_{DSM}(\theta) = \mathbb{E}_{x\sim p_0}\mathbb{E}_{y\sim q_t(\cdot\mid x)}\left\| s_\theta(y,t) - \nabla_y \log q_t(y\mid x) \right\|^2,
\end{equation}
where $q_t(\cdot\mid x)$ denotes the transition density of the forward SDE.

This training procedure is summarized in Algo. \ref{algo_training_traditional} and works well in Euclidean space: by choosing $U$ simply as $\frac{1}{2}\norm{x}^2$ (whose gradient is $\nabla U(x)=x$), the forward SDE is linear, called the Ornstein-Uhlenbeck process, whose transition kernel $q$ has a closed-form solution.

\begin{algorithm}
    \SetAlgoLined
    
    Input: Data distribution $p_0$, potential function $U$, time $T$
    \For{each training step}{
        Sample $x_0\sim p_0$;\\
        Sample $t\sim U[0, T]$;\\
        Sample $y\sim q_{t}(\cdot\mid x_0)$;\\
        Update $\theta$ by descending $\nabla_\theta \norm{s_\theta(y, t) - \nabla_y \log q_{t}(y| x_0)}^2$;
    }
    \caption{Training process for DSM}
    \label{algo_training_traditional}
\end{algorithm}

However, when being generalized to a manifold, the transition kernel $q$ of the forward SDE becomes intractable: Due to the involvement of curvature, the forward SDE is nonlinear, and thus does not admit a closed-form solution. To see this more clearly, we can write down the expression for Brownian motion in a local coordinate chart:
\begin{equation}
dx_t = \frac{1}{2} \operatorname{div}_{g} \nabla_g (x_t) dt + \sqrt{g^{-1}(x_t)} dW_t
\end{equation}
where both $ \operatorname{div}_{g} \nabla_g (x_t)$ and $\sqrt{g^{-1}(x_t)}$ are generally non-linear. The nonlinearity of the manifold makes the transition density no longer have a closed-form expression, so that even simulating Brownian motion becomes intractable. As an example, the computation of the transition density on a 2-dimensional sphere involves the sum of a series of functions, which is already non-trivial \citep{de2022riemannian}.

These difficulties, coming from the lack of explicit transition densities and the difficulty of simulating Brownian motion, are intrinsic to the manifold itself. As discussed in Sec. \ref{sec_introduction}, prior work develops generative models on manifolds by approximating the transition kernel and the simulation of Brownian motion, leading to numerical error, implementation difficulty, or the requirement of a small step size in both training and inference.
\vspace{-5mm}
\section{Methodology}
\subsection{Kinetic Langevin diffusion on manifolds}
To address the challenges of momentumless Langevin diffusion on manifolds, we introduce momentum, which will be of critical help, and consider a manifold version of kinetic Langevin dynamics instead. Given a smooth, connected Riemannian manifold $(\M,g)$, the kinetic Langevin dynamics is an SDE on the tangent bundle $T\M$, given by the following convenient coordinate-free form
\begin{equation}
    \label{eqn_forward_sde_manifold_ideal}
    \begin{cases}
        \dot{x}=v\\
        dv=-\nabla U(x)dt-\gamma(t) v dt+S(x, v)dt+\sqrt{2\gamma(t)}\,\sigma\, dW_t
    \end{cases}
\end{equation}
where $(x,v)\in T\M$, i.e., $x\in\M$ and $v\in T_x\M$; $U(x)$ again denotes the potential energy satisfying Assumption \ref{assumption_potential}; $\gamma(t)>0$ is a (possibly time-dependent) friction coefficient and $\sigma>0$ a noise-scale parameter; $S(x,v)$ is the geodesic spray, the curvature correction making $\dot{x}=v$, $\dot{v}=S(x,v)$ a geodesic on $T\M$; and $dW_t$ is white noise acting in the Euclidean tangent spaces $T_x\M$, where it is well-defined \citep{emery1989stochastic,elworthy1982stochastic,hsu2002stochastic}.

The following theorem shows the invariant distribution of SDE Eq. \eqref{eqn_forward_sde_manifold_ideal}. The base measure on $T\M$ is the Liouville measure $\muL$ which is the product of the Riemannian volume form $\mug$ on $\M$ and the Lebesgue measure induced by the Riemannian metric on each tangent fiber $T_x\M\cong\mathbb{R}^d$.
\begin{theorem}[Invariant distribution of the kinetic Langevin dynamics]
\label{thm_invariant_distribution_kinetic_Langevin}
Assume $\M$ is connected and without boundary, and that $U$ satisfies Assumption~\ref{assumption_potential}. Then the SDE \eqref{eqn_forward_sde_manifold_ideal} admits the invariant measure
\begin{equation}
    \label{eqn_invariant_distribution}
    p_*(dx,dv)=\frac{1}{Z}\exp\left(-U(x)-\frac{\norm{v}^2}{2\sigma^2}\right) \muL(x,v),
\end{equation}
\hfill $\triangleright$ Proof: Appendix~\ref{sec_proof_kinetic_langevin}.
\end{theorem}

Similar to the Euclidean counterpart, the kinetic Langevin dynamics on a manifold also admits a time-reversal symmetry, and the backward SDE is given by the following theorem.
\begin{theorem}[Time-reversed kinetic Langevin dynamics]
\label{thm_backward_sde}
Let $p_t$ denote the marginal density of \eqref{eqn_forward_sde_manifold_ideal} at time $t$. Then the time-reversed process satisfies
\begin{equation}
    \label{eqn_backward_sde_manifold_ideal}
    \begin{cases}
        \dot{x}=-v,\\
        d v = \bigl(\nabla U(x)+\gamma(t) v - S(x,v)\bigr)\,dt + 2\gamma(t)\sigma^2\,\nabla_\xi\log p_{T-t}(x,v)\,dt + \sqrt{2\gamma(t)}\,\sigma\,dW_t,
    \end{cases}
\end{equation}
where $\nabla_\xi$ denotes the vertical gradient on $T\M$ (the gradient with respect to the velocity coordinates in any local chart). \hfill $\triangleright$ Proof: Appendix~\ref{sec_proof_backward_sde}.

\end{theorem}

Note that directly evaluating the transition kernel of \eqref{eqn_forward_sde_manifold_ideal} is still infeasible, also due to the nonlinearity of the manifold. However, comparing \eqref{eqn_forward_sde_manifold_ideal} with the DSM objective for the momentumless Langevin dynamics in \eqref{eqn_dsm_momentumless}, we see the stochastic term (Brownian increment) directly acts on $x$ in Eq.\eqref{eqn_dsm_momentumless}, but here it directly acts on $v$ and affects $x$ only indirectly (hypoelliptically). $v$ is in a linear tangent space, and such difference provides the main tool to develop the splitting diffusion in the next section.

\subsection{Splitting forward diffusion}
\label{sec_splitting_forward_diffusion}
In Eq. \eqref{eqn_forward_sde_manifold_ideal}, the non-linearity from the geodesic spray $S$ is injected into Brownian motion through the coupling between $x$ and $v$, meaning that Eq. \eqref{eqn_forward_sde_manifold_ideal} lacks the closed-form transition kernel and cannot be used as our forward diffusion process directly even when $U(x)\equiv 0$.

To resolve this difficulty, we draw on operator splitting theory \citep{mclachlan2002splitting} and view the right-hand side of Eq. \eqref{eqn_forward_sde_manifold_ideal} as the sum of two vector fields, each of which has a tractable flow: (1) the stochastic momentum update, which acts only in the tangent space; and (2) the nonlinear Hamiltonian dynamics along the base manifold, which is deterministic.

\noindent
\begin{minipage}[t]{0.48\linewidth}
\begin{equation}
\label{eqn_SDE_forward_v}
\begin{cases}
    \dot{x}=0,\\
    dv=-\gamma_n v\,dt+\sqrt{2\gamma_n}\,\sigma\,dW.
\end{cases}
\end{equation}
\end{minipage}
\hfill
\begin{minipage}[t]{0.48\linewidth}
\begin{equation}
\label{eqn_SDE_forward_x}
\begin{cases}
    \dot{x}=v,\\
    dv=\bigl(-\nabla U(x)+S(x,v)\bigr)dt.
\end{cases}
\end{equation}
\end{minipage}

\vspace{0.5em}
\noindent
Here, on the $n$-th interval, the (possibly time-dependent) friction $\gamma(t)$ of the continuous dynamics \eqref{eqn_forward_sde_manifold_ideal} is held constant at its value $\gamma_n$, so that the OU sub-step \eqref{eqn_SDE_forward_v} is a linear SDE with a closed-form Gaussian kernel. A time-varying friction is thus realized across intervals as the schedule $\{\gamma_n\}_{n=1}^N$.

\begin{wrapfigure}{r}{0.3\linewidth}
    \centering
    \includegraphics[width=\linewidth]{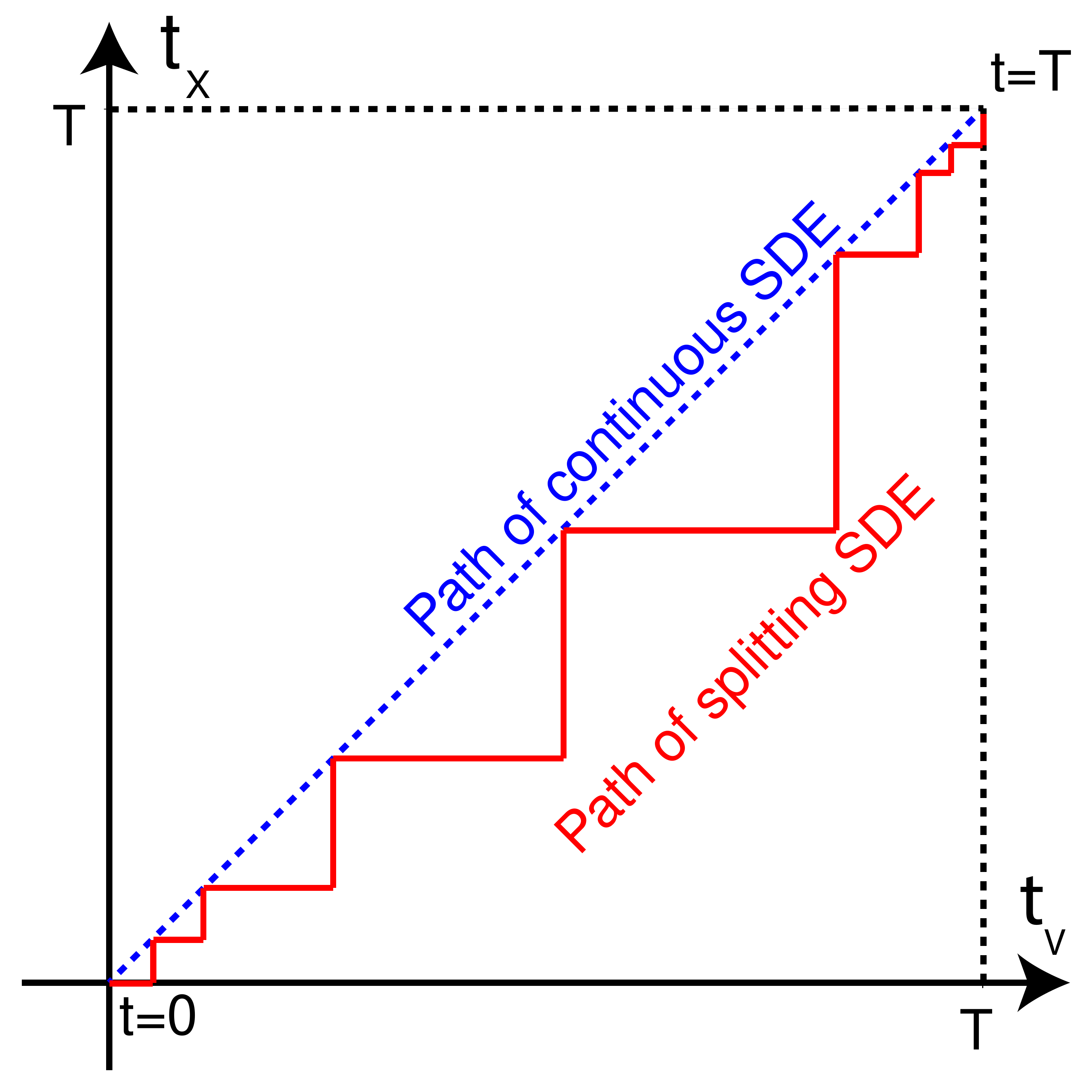}
    \caption{Illustration of the splitting-process time variable $\tau$ and its relation to the physical time $t$, where approximately $\tau\approx 2t$. The diagonal blue dashed line is the ideal time-evolvement in Eq. \eqref{eqn_forward_sde_manifold_ideal}, and the zigzag red stairs is the time-evolvement of the splitting process: the horizontal part represents the stochastic momentum update Eq. \eqref{eqn_SDE_forward_v}, and the vertical parts represent the deterministic geodesic transport Eq. \eqref{eqn_SDE_forward_x}.}
    \label{fig_scheduler_illustrator}
    \vspace{-15mm}
\end{wrapfigure}

The integration process of the two sub-dynamics will be in a zig-zag style determined by a splitting scheduler.

\begin{definition}[Splitting scheduler]
\label{def_scheduler}
A strictly increasing sequence $(t_n)_{n\ge 0}$ is called a \emph{Splitting scheduler} if it satisfies $t_0=0$, $t_n\to \infty$ when $n\to\infty$ and step sizes $h_n:=t_{n}-t_{n-1}\to 0$ as $n\to\infty$.
\end{definition}
In practice we truncate to a finite number of intervals, $n=1,\dots,N$, and denote the terminal time $t_N=T$.

Here $t$ is the physical time of \eqref{eqn_forward_sde_manifold_ideal}, while the splitting chain runs each sub-step \eqref{eqn_SDE_forward_v}, \eqref{eqn_SDE_forward_x} for a full duration $h_n$ (rather than $h_n/2$ each), so advancing $t$ by $h_n$ costs $2h_n$ of \emph{splitting time} $\tau\approx 2t$. We index the zigzag chain and the score network's time input by $\tau$, with the two sub-dynamics on the $n$-th interval alternating on $\tau\in[2t_{n-1},\,2t_{n-1}+h_n)$ (stochastic momentum update, base point $x_{n-1}$) and $\tau\in[2t_{n-1}+h_n,\,2t_n)$ (deterministic transport). As a result, the condition $t_0=0$ initializes the chain at the data distribution; $t_n\to\infty$ ensures the chain can approach the invariant distribution in Eq. \eqref{eqn_invariant_distribution}; and $h_n\to 0$ provides temporal refinement so that the splitting approximation is accurate. The splitting time variable $\tau\in [0, 2T]$ is illustrated in Fig.~\ref{fig_scheduler_illustrator}.

For both sub-dynamics, we only require a numerical solution satisfying momentum reversal equivariance (introduced later in Def.~\ref{def_momentum_reversal_integrator}). This choice of splitting the kinetic Langevin SDE into a conservative Hamiltonian system and an OU process makes the integration at the single-step level feasible while retaining the physics intuition behind it.

\paragraph{OU process Eq.~\ref{eqn_SDE_forward_v} (Stochastic)} In the sub-step, $x$ is frozen and we only run the velocity $v$ in $T_x\M$, which is a linear SDE in a Euclidean space. The SDE for $v$ is an Ornstein-Uhlenbeck (OU) and admits a closed-form transition kernel
\begin{equation}
    \label{eqn_OU_solution}
    v_{t+\delta} = e^{-\gamma_n\delta} v_t + \sigma\sqrt{1-e^{-2\gamma_n\delta}}\,\eta,\qquad \eta\sim\mathcal{N}(0,I_{T_x\M}).
\end{equation}

Hence the local transition kernel on this interval is given by
\begin{equation*}
    q(v_{t+\delta}\mid v_t)=\mathcal{N}\big(e^{-\gamma_n\delta}v_t,\; \sigma^2(1-e^{-2\gamma_n\delta})I\big),
\end{equation*}
and the associated score is obtained in closed form.

\paragraph{Hamiltonian step Eq.~\ref{eqn_SDE_forward_x} (Deterministic)} On the sub-interval $[2t_{n-1}+h_n,\;2t_n)$, Eq. \eqref{eqn_SDE_forward_x} is a nonlinear ODE for Hamiltonian dynamics, which is fully deterministic and does not need a probabilistic transition kernel. It is integrated using the momentum reversal equivariant numerical integrator ($\MREI$):

\begin{definition}[Momentum reversal equivariance of the numerical integrator]
\label{def_momentum_reversal_integrator}
A numerical integrator $\MREI(\cdot,\cdot,h):T\M\to T\M$ for the deterministic transport ODE \eqref{eqn_SDE_forward_x}, defined for every step size $h>0$, is called a \emph{momentum reversal equivariant integrator (MREI)} if for any $x_0\in\M$, $v_0\in T_{x_0}\M$, and $h>0$, writing $(x_1,v_1)=\MREI(x_0,v_0,h)$, the time-reversed version satisfies $(x_0,-v_0)=\MREI^{-1}(x_1,-v_1,h)$ is feasible, where $\MREI^{-1}(\cdot,\cdot,h)$ denotes the inverse map of $\MREI(\cdot,\cdot,h)$.
\end{definition}
The availability of momentum reversal equivariant numerical integrators for Eq. \eqref{eqn_SDE_forward_x} preserves the time-reversal symmetry of the underlying Hamiltonian dynamics, enabling us to construct momentum reversal equivariant backward samplers without introducing additional numerical error. One example of such an integrator is the exact solution. However, when the exact solution is unavailable or too expensive, we can instead choose a cheaper approximation of the exponential map and parallel transport; e.g., although the exact solution is available on the Stiefel manifold ($U\equiv 0$), we can still choose $\MREI$ as the Cayley map for faster computation.

\begin{assumption}[Existence of MREI]
We assume the chosen geometric integrator is momentum reversal equivariant (Def. \ref{def_momentum_reversal_integrator}).
\end{assumption}

We alternate these two steps to simulate the forward process; the procedure is summarized in Algo. \ref{algo_forward_splitting}. Unlike methods that approximate the Brownian motion transition kernel on $\M$, the splitting forward process introduces no additional approximation from the manifold geometry itself.
\begin{algorithm}[h]
    \SetAlgoLined
    \textbf{Hyperparameter}: Initial condition $(x_0, v_0)$, Time list $[t_0, \dots, t_N]$, friction parameter $\gamma_n, n=1, \dots, N$, noise scale $\sigma$

    Sample $W_n$ with iid Gaussian.

    \For{$n=1,\cdots,N$ 
    }{
        $h_n=t_n-t_{n-1}$;\\
        $\tilde{v}_{n-1}=e^{-\gamma_n h_n}v_{n-1}+\sigma\sqrt{1-e^{-2\gamma_n h_n}} W_n$; \\
        $(x_{n}, v_{n})=\MREI(x_{n-1}, \tilde{v}_{n-1}, h_n)$; \\
        
    }
         \Return{$(x_n, v_n)_{n=0}^N$}
     \caption{Forward Splitting Diffusion}
  \label{algo_forward_splitting}
\end{algorithm}

As the step size between zigzags shrinks, the discrete splitting chain is expected to approach the invariant law in Eq. \eqref{eqn_invariant_distribution}, namely the stationary distribution of the continuous dynamics in Eq. \eqref{eqn_forward_sde_manifold_ideal}. We make this precise below.

\begin{assumption}[Consistency to continuous invariant law]
\label{assumption_consistency}
As the step size $h\to 0$ and the scheduler is refined, the discrete splitting chain (transport by $\MREI$ then OU momentum refresh) converges to the invariant distribution of the continuous kinetic Langevin dynamics.
\end{assumption}

This is a standard property of splitting schemes that alternate a momentum reversal equivariant deterministic map with an ergodic stochastic kernel, guaranteed by operator-splitting theory~\citep{mclachlan2002splitting} in Euclidean space; related manifold results exist for overdamped Langevin \citep{bharath2025sampling,laurent2022order} and for kinetic Langevin on compact Lie groups \citep{kong2024convergence}. For a general manifold and general $\MREI$, proving this remains an open question, though given these Euclidean and partial-manifold results it is generally believed to hold.

\subsection{Splitting backward distribution}
Because of the structure of the forward process, the backward process is also tractable:
\paragraph{Reversed Velocity refresh} On the reversed OU interval (the reverse-time counterpart of \eqref{eqn_SDE_forward_v}) the base point is frozen and the velocity follows the time-reversed OU with an added score term:
\begin{equation}
\label{eqn_SDE_backward_v}
    \begin{cases}
        \dot{x}=0,\\
    d v = \gamma_n v\,dt + 2\gamma_n\sigma^2\,\nabla_v \log p_{T-t}(x,v)\,dt + \sqrt{2\gamma_n}\,\sigma\,d\bar W_t,
    \end{cases}
\end{equation}
When working with the OU kernel over a single discrete step of length $\delta$, the reverse conditional is again Gaussian with mean shifted by the fiber score; this is the quantity approximated by the denoising network in the DSM objective.

\paragraph{Reversed Hamiltonian step} On the reversed deterministic transport interval the dynamics is the time-reverse of \eqref{eqn_SDE_forward_x}. Because the integrator $\MREI$ is momentum reversal equivariant, the reverse transport over a step of length $\delta>0$ is implemented by applying the inverse map $\MREI^{-1}(\cdot,\cdot,\delta)$:
\begin{equation*}
    (x_{t-\delta},v_{t-\delta}) = \MREI^{-1}(x_t,v_t,\delta).
\end{equation*}

\subsection{Loss function and training}
\label{sec_loss_and_training}
The reverse process Eq. \eqref{eqn_SDE_backward_v} shows that the score function (approximated by a neural network with parameter $\theta$) $s(x, v, \tau; \theta):=\nabla_v \log p_{\tau}(x,v)$ on the substep where $\tau=2t_n+\delta\in[2t_n,\,2t_n+h_{n+1}]$. Taking condition on $(x_n, v_n)$ gives
\begin{equation}
\label{eqn_dsm_identity_momentum}
    \nabla_v \log p_\tau(x_n,v)
    =\E_{x_0\sim p_0}\E_{v_0\sim N(0, \sigma^2 I; T_{x_0}\M)}\E_{(x_n,v_n)\mid (x_0, v_0)}\E_{v_\tau|v_n}\!\left[\nabla_v \log q_\delta(v_\tau\mid v_n)\right]
\end{equation}
By the closed-form OU kernel $q_\delta(v\mid v_n)=\mathcal N\!\big(e^{-\gamma_{n+1}\delta}v_n,\;\sigma^2(1-e^{-2\gamma_{n+1}\delta})I\big)$, we have

\begin{equation}
\label{eqn_local_kernel_score}
    \nabla_v \log q_\delta(v\mid v_n)
    =\frac{e^{-\gamma_{n+1}\delta}v_n - v}{\sigma^2(1-e^{-2\gamma_{n+1}\delta})}
    =-\frac{\eta}{\sigma\sqrt{1-e^{-2\gamma_{n+1}\delta}}},    
\end{equation}
where
\begin{equation*}
    \eta:=\frac{v - e^{-\gamma_{n+1}\delta}v_n}{\sigma\sqrt{1-e^{-2\gamma_{n+1}\delta}}}\sim N(0, I)
\end{equation*}

Eventually, the loss function we use for training has zero gradient exactly when $s(x, v, \tau; \theta)=\nabla_v \log p_{\tau}(x,v)$, and it is chosen as
\begin{align*}
    \L(\theta)=&\E_{x_0\sim p_0}\E_{v_0\sim N(0, \sigma^2 I; T_{x_0}\M)}\E_{n\sim U[0, N-1]} \E_{\delta\sim U[\epsilon, h_{n+1}]}\E_{\eta\sim N[0, I; T_{x_n}\M]}\\
    &\norm{\sigma\sqrt{1-e^{-2\gamma_{n+1}\delta}}\, s\left(x_n, e^{-\gamma_{n+1}\delta} v_n + \sigma\sqrt{1-e^{-2\gamma_{n+1}\delta}}\eta, 2t_n+\delta; \theta\right)+\eta}^2
\end{align*}
Here $\epsilon$ is a small number to avoid singularity of the loss function; see Remark~\ref{rmk_no_endpoint_singularity} below for why the singularity is only in the per-sample label and not in the score itself.

Note that the training is only performed on the interval $\tau\in [2t_n, 2t_n+h_{n+1}]$ where we run SDE Eq. \eqref{eqn_SDE_forward_v}. For $\tau\in [2t_n+h_{n+1}, 2t_{n+1}]$ where we run ODE Eq. \eqref{eqn_SDE_forward_x}, we do not perform training because the evolution is deterministic.

\begin{remark}[No singularity of the target at the left endpoint of an interval]
\label{rmk_no_endpoint_singularity}
The single-sample label $-\eta/\bigl(\sigma\sqrt{1-e^{-2\gamma\delta}}\bigr)$ diverges as $\delta\to 0$ at each interval's left endpoint, but the score itself does not: the network fits this label's conditional mean, which stays finite and continuous through every endpoint, since (unlike at $t=0$ in standard diffusion) the joint density of $(x,v)$ there is regular. Only the label's variance explodes, which is why we use a non-zero $\epsilon$ to avoid sampling $\tau$ exactly at the endpoint; Fig.~\ref{fig_torus_single_point} validates this numerically.
\end{remark}

We can therefore train the score network using the loss above. A related idea appears in local DSM \citep{singhal2024s}; our use here is tailored to the split OU step on the tangent bundle. The resulting training algorithm is summarized in Algorithm \ref{algo_training}. 

\begin{algorithm}[htb]
    \SetAlgoLined
    \textbf{Hyperparameter}: Time list $[t_0, \dots, t_N]$, friction parameter $\{\gamma_i\}_{i=1}^N$, noise scale $\sigma$, Number of epochs $N_{epoch}$, Resample trajectory frequency $N_{reuse}$, $M_x$ (batch size for $x$), $M_t$ (batch size for $t$)

    \textbf{Input}: Manifold data points $\{x_m\}_{m=1}^M$, Parameter initialization $\theta_0$

    \For{$i=0,1,2\cdots $ 
     }{
        \If{$i \bmod N_{reuse}==0$}{
            \tcc{Run the splitting forward process by Algo. \ref{algo_forward_splitting} for each samples $\{(x_0^m, v_0^m)\}_{m=1}^M$}
            \For{$m=1, \dots, M$}{
                Sample $v_0^m\sim\mathcal{N}(0,\sigma^2 I; T_{x_0^m}\M)$;\\
                $\{(x_n^m, v_n^m)\}_{n=0}^N=\text{Algo. \ref{algo_forward_splitting}}(x_0^m, v_0^m, [t_0, \dots, t_N], \{\gamma_i\}, \sigma)$
            }
        }
        \tcc{Get sampled forward trajectory from dataloader}
        \For{$b=1, \dots, B$}{
            $(m_b, n_b)\sim \Unif([1, \dots, M])\times \Unif([0, \dots, N-1])$ for $b=1, \dots, B$\\
            Sample step ratio $\r_b\sim \Unif[0, 1]$ i.i.d.\\
            Denote $\left(\x_b, \v_b, \t_b, \h_b\right):=\left(x_{n_b}^{m_b}, v_{n_b}^{m_b}, t_{n_b}, \r_b (t_{n_b+1}-t_{n_b})\right)$ from sampled trajectory\\
            Sample i.i.d. noise $\{\N_b\}_{b=1}^B\sim \mathcal{N}(0,I; T_{\x_b}\M)$
        }
        Calculate
        \begin{equation*}
            \resizebox{0.82\linewidth}{!}{$\displaystyle l(\theta):=\frac{1}{B} \sum_{b=1}^B \norm{\sigma\sqrt{1-e^{-2\gamma_{n_b+1}\h_b}}\, s\bigl(\x_b, e^{-\gamma_{n_b+1}\h_b} \v_b + \sigma\sqrt{1-e^{-2\gamma_{n_b+1}\h_b}}\N_b, 2\t_b+\h_b; \theta\bigr)+\N_b}^2$}
        \end{equation*}
        $\theta_{i+1}=\text{optimizer\_step}(\theta_i, l(\theta_i))$
    }
    \Return{$\theta$}
     \caption{Splitting diffusion (Training)}
  \label{algo_training}
\end{algorithm}

\subsection{Inference}
\label{sec_inference}
During inference we use the same time grid and friction schedule as in training. The backward process of the Hamiltonian step is always ODE, implemented via the inverse map $\MREI^{-1}$ of the momentum reversal equivariant integrator (Def.~\ref{def_momentum_reversal_integrator}). However, as in standard diffusion models, we can optionally refine each reverse OU leg with additional sub-steps to improve sample quality on the interval $[t_{n-1}, t_n]$. The backward process of the OU process can use either ODE or SDE, as in standard score-based models \citep{song2020score}. Details are given in Algorithm \ref{algo_inference}. 
\begin{algorithm}[htb]
    \SetAlgoLined
    \textbf{Hyperparameter}: Time list $[t_0, \dots, t_N]$; friction parameter $\gamma_n, n=1, \dots, N$; noise scale $\sigma$; refine schedule $R_n, n=1, \dots, N$; sampler mode $\in\{\texttt{SDE},\texttt{ODE}\}$

    \textbf{Input}: Neural network parameters $\theta$

    \textbf{Initialization}: $x_N\sim \Unif(\M)$, $v_N\sim N(0, \sigma^2 I; T_{x_N}\M)$

     \For{$n=N,\cdots,1$
     }{
        $h_n=t_n-t_{n-1}$;\\
        $(x_{n-1}, \tilde{v}_n)=\MREI^{-1}(x_n, v_n, h_n)$;

        \For{$r=1, \dots, R_n$}{
            $\delta_{r-1} = (1 - \frac{r-1}{R_n}) h_n$;\\
            $s_{n-\frac{r}{R_n}}=s(x_{n-1}, \tilde{v}_{n-\frac{r-1}{R_n}}, 2t_{n-1} + \delta_{r-1}; \theta)$;

            \Switch{\normalfont mode}{
                \uCase{\texttt{SDE}}{
                    Sample $\eta \sim N(0, I; T_{x_{n-1}}\M)$ i.i.d.\\
                    $\tilde{v}_{n-\frac{r}{R_n}}=e^{\gamma_n \frac{h_n}{R_n}}\tilde{v}_{n-\frac{r-1}{R_n}}+2\sigma^2(e^{\gamma_n \frac{h_n}{R_n}}-1)s_{n-\frac{r}{R_n}}+\sigma\sqrt{e^{2\gamma_n \frac{h_n}{R_n}}-1}\,\eta$;
                }
                \uCase{\texttt{ODE}}{
                    $\tilde{v}_{n-\frac{r}{R_n}}=e^{\gamma_n \frac{h_n}{R_n}}\tilde{v}_{n-\frac{r-1}{R_n}}+\sigma^2\bigl(e^{\gamma_n \frac{h_n}{R_n}}-1\bigr)s_{n-\frac{r}{R_n}}$;
                }
            }
        }
        $v_{n-1}=\tilde{v}_{n-1}$;
    }
    \Return{$x_0$}
    \caption{Splitting Diffusion (Inference)}
  \label{algo_inference}
\end{algorithm}

\subsection{NLL loss Evaluation}
Negative log-likelihood (NLL) is a standard evaluation metric for generative models. In the Euclidean setting, exact NLL is computed via the instantaneous change-of-variables formula of the probability flow ODE \citep{chen2018neural,song2020score}, and is used as a benchmark in, e.g., RSGM \citep{de2022riemannian} and TDM \citep{zhu2024trivialized}. Computing NLL requires evaluating the divergence of the probability flow ODE velocity field. In the Euclidean setting this is straightforward, but in our framework the learned distribution lives on the tangent bundle $T\M$, and the notion of divergence on $T\M$ depends on the choice of volume measure.

We resolve this by equipping $T\M$ with the \emph{Sasaki metric}, the canonical Riemannian metric on $T\M$ induced by the base metric $g$ on $\M$. Under the Sasaki metric, the divergence of a purely vertical vector field reduces to the fiberwise Euclidean divergence (Lemma~\ref{lemma_divergence_vertical}), making the NLL computation tractable. The following theorem gives the resulting log-likelihood formula.

\begin{theorem}
    \label{thm_nll}
    Let $d = \dim(\M)$, and let $s_\theta(x,v,t)$ denote the vertical score approximation. Consider the probability flow ODE associated with the splitting diffusion,
    \begin{equation}
    \label{eqn_pf_ode_tm}
        \begin{cases}
            \dot{x}=v,\\
            \dot{v}=-\nabla U(x)+S(x,v)-\gamma(t)v-\gamma(t)\sigma^2 s_\theta(x,v,t).
        \end{cases}
    \end{equation}
    If $p_t(x,v)$ denotes the density of $(x_t,v_t)$ with respect to the Sasaki volume on $T\M$, then along any solution trajectory of \eqref{eqn_pf_ode_tm}, the log-likelihood satisfies
    \begin{align*}
        \log p_0(x_0, v_0) = \log p_T(x_T, v_T) - \int_0^T \left( \gamma(t) d + \gamma(t)\sigma^2 \nabla_v \cdot s_\theta(x_t, v_t, t) \right) dt.
    \end{align*}
    \hfill $\triangleright$ Proof: Appendix~\ref{sec_proof_nll}.

\end{theorem}
\section{Numerical Experiment}

\label{sec_experiments}
All experiments are conducted on a single V100 GPU. We validate correctness on the flat torus (Sec.~\ref{sec_experiment_torus}), apply it to non-orientable and non-compact manifolds (Sec.~\ref{sec_experiment_more_manifolds}, \ref{sec_experiment_gmm_so3}), and test scalability to high dimension on the Stiefel manifold with a cheap retraction (Sec.~\ref{sec_experiment_qm9}). ODE inference is used by default, with $\gamma\equiv 0$ on compact manifolds for simplicity.

\subsection{Correctness checks using Torus \texorpdfstring{$\mathbb{T}^2$}{T2}}
\label{sec_experiment_torus}
\begin{figure}[h]
    \centering
    \begin{minipage}[t]{0.3\linewidth}
        \centering
        \includegraphics[width=\linewidth]{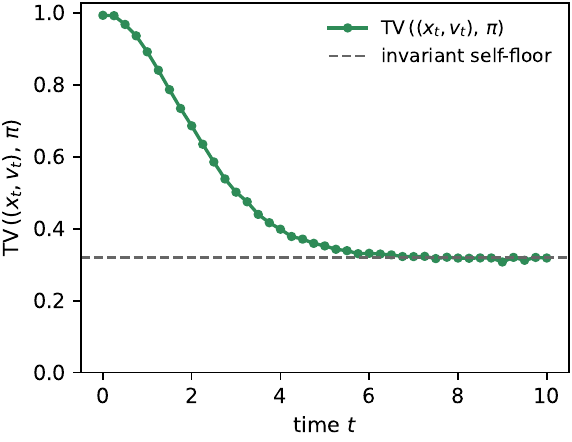}\\[-2pt]
        {\small (a) convergence to $\pi$}
    \end{minipage}\hfill
    \begin{minipage}[t]{0.3\linewidth}
        \centering
        \includegraphics[width=\linewidth]{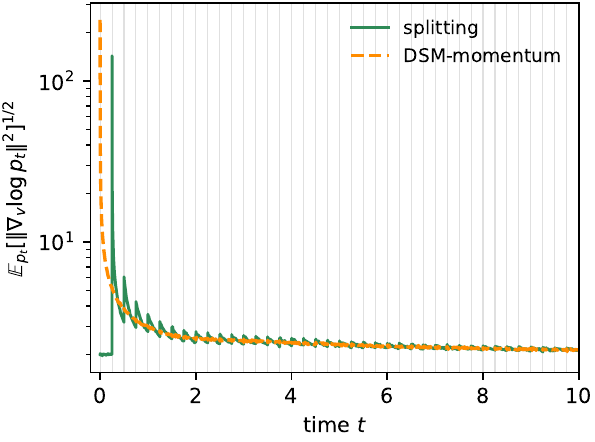}\\[-2pt]
        {\small (b) analytic target score}
    \end{minipage}\hfill
    \begin{minipage}[t]{0.3\linewidth}
        \centering
        \includegraphics[width=\linewidth]{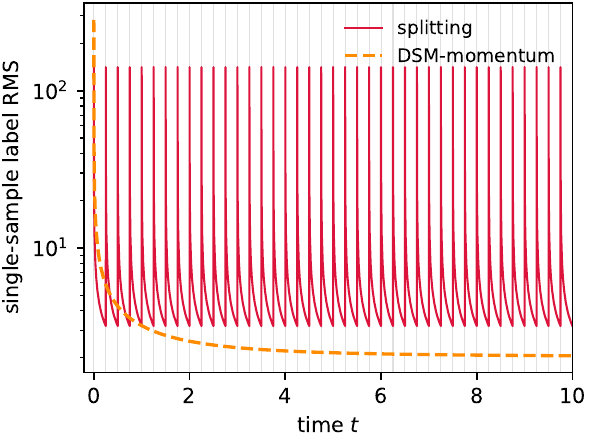}\\[-2pt]
        {\small (c) single-sample label RMS}
    \end{minipage}
    \caption{Single-point dataset on $\mathbb{T}^2$, where the forward kernel is a single Gaussian and everything is closed-form. (a) Total-variation distance between the joint tangent-bundle law of $(x_t,v_t)$ and the invariant law $\pi=\mathrm{Uniform}(x)\times\mathcal{N}(0,\sigma^2 I)(v)$ decays to the finite-sample self-floor (terminal TV $0.319$ vs.\ floor $0.320$), and the terminal velocity variance $\mathrm{Var}(v_T)=0.496$ matches $\sigma^2=0.5$. (b) The analytic vertical score of splitting stays finite and continuous through every interval left endpoint (vertical lines) and closely follows the continuous one-shot DSM-momentum kernel. (c) The single-sample label RMS of splitting diverges at every left endpoint in a sawtooth pattern, while DSM-momentum diverges only as $t\to 0$; together with (b), this shows that the endpoint difficulty is statistical (label variance) rather than a singularity of the target (Remark~\ref{rmk_no_endpoint_singularity}).}
    \label{fig_torus_single_point}
\end{figure}

\begin{figure}[h]
    \centering
    \begin{minipage}[t]{0.32\linewidth}
        \centering
        \includegraphics[width=\linewidth]{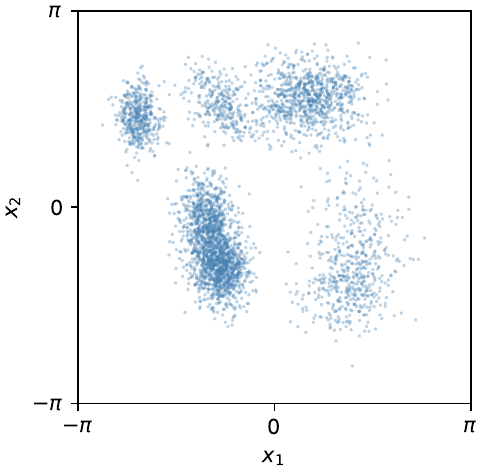}\\[-2pt]
        {\small (a) GMM data}
    \end{minipage}\hfill
    \begin{minipage}[t]{0.32\linewidth}
        \centering
        \includegraphics[width=\linewidth]{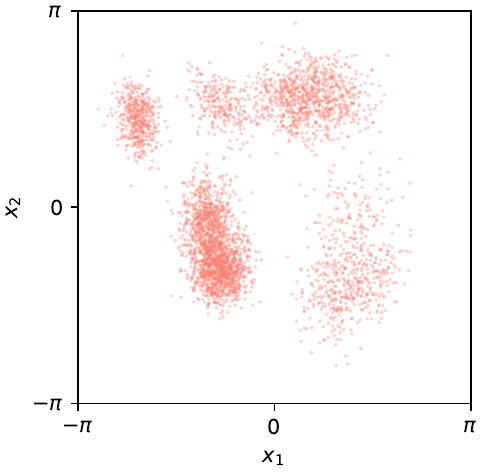}\\[-2pt]
        {\small (b) samples from analytic score}
    \end{minipage}\hfill
    \begin{minipage}[t]{0.32\linewidth}
        \centering
        \includegraphics[width=\linewidth]{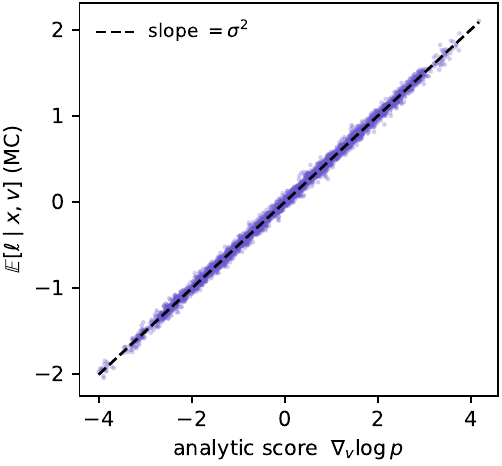}\\[-2pt]
        {\small (c) label mean vs.\ analytic score}
    \end{minipage}
    \caption{GMM dataset on $\mathbb{T}^2$, checking the training objective without any network training. (a) Training data. (b) Samples generated by the inference algorithm using the closed-form analytic score in place of the network reproduce the data modes, with $\mathrm{TV}(\text{gen},\text{data})=0.085$ against a finite-sample floor of $0.053$. (c) The conditional mean of the single-sample training label $\E[\ell\mid x,v]$ plotted against the analytic score lies on a line with slope $0.5006\approx\sigma^2$ and correlation $0.9988$, confirming that the objective is an unbiased estimate of the analytic score up to the known constant scale.}
    \label{fig_torus_gmm}
\end{figure}

Before diving into complicated manifolds, we use the torus to check the correctness of our algorithm. On this flat space, the global transition kernel of the splitting forward process is fully known. In Fig.~\ref{fig_torus_single_point}, we take the dataset to be a single point and verify the convergence to the invariant distribution and the regularity of the score function. Fig.~\ref{fig_torus_gmm} uses a GMM distribution to show the correctness of the training objective, by verifying that the analytic score generates correct samples and that the training objective is an unbiased estimate of the analytic score.

\subsection{Additional Manifolds: Klein Bottle, Real projective space, and Hyperbolic Plane}
\label{sec_experiment_more_manifolds}
\begin{figure}[h]
    \centering
    \begin{minipage}[t]{0.25\linewidth}
        \centering
        \includegraphics[width=\linewidth]{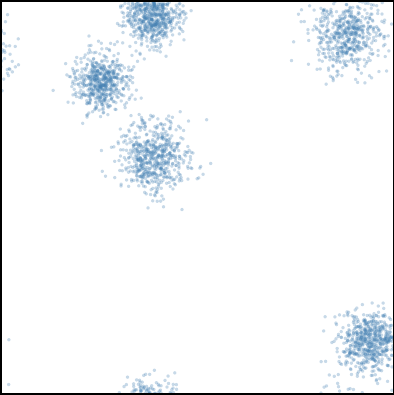}\\[-2pt]
        {\small (a) Klein bottle $K^2$, data}
    \end{minipage}
    \begin{minipage}[t]{0.25\linewidth}
        \centering
        \includegraphics[width=\linewidth]{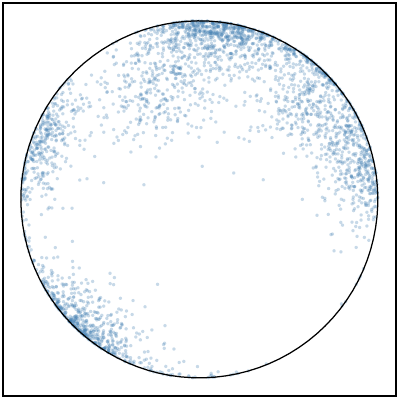}\\[-2pt]
        {\small (b) $\mathbb{RP}^2$, data}
    \end{minipage}
    \begin{minipage}[t]{0.25\linewidth}
        \centering
        \includegraphics[width=\linewidth]{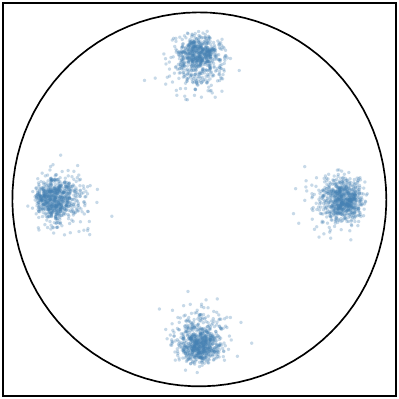}\\[-2pt]
        {\small (c) $\mathbb{H}^2$, data}
    \end{minipage}

    \vspace{4pt}

    \begin{minipage}[t]{0.25\linewidth}
        \centering
        \includegraphics[width=\linewidth]{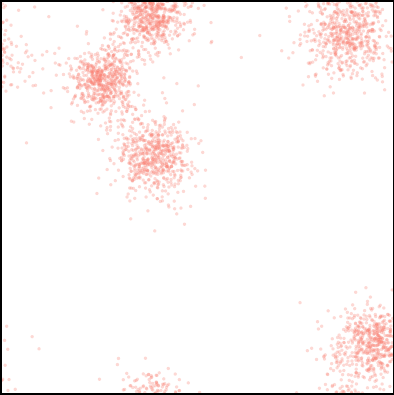}\\[-2pt]
        {\small (d) Klein bottle, generated}
    \end{minipage}
    \begin{minipage}[t]{0.25\linewidth}
        \centering
        \includegraphics[width=\linewidth]{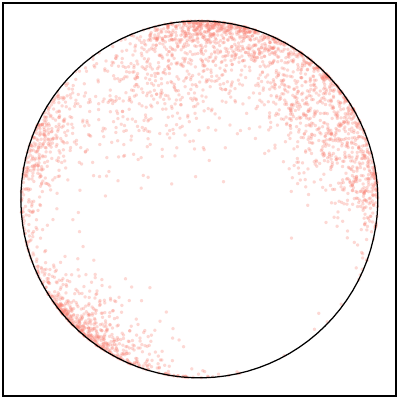}\\[-2pt]
        {\small (e) $\mathbb{RP}^2$, generated}
    \end{minipage}
    \begin{minipage}[t]{0.25\linewidth}
        \centering
        \includegraphics[width=\linewidth]{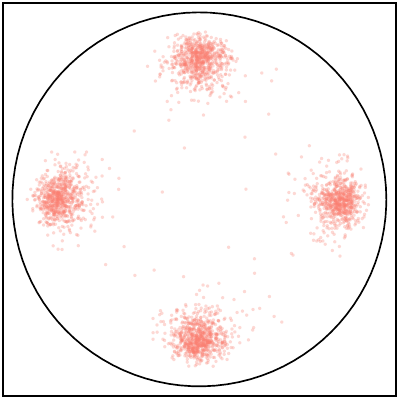}\\[-2pt]
        {\small (f) $\mathbb{H}^2$, generated}
    \end{minipage}
    \caption{Splitting diffusion on additional manifolds. Top row: training data; bottom row: generated samples. (a,d) Klein bottle and (b,e) $\mathbb{RP}^2$, compact non-orientable manifolds; (c,f) the non-compact hyperbolic plane $\mathbb{H}^2$ (curvature $-1$, shown on the Poincar\'e disk, whose boundary circle is at infinity) with data from a 4-component wrapped-normal mixture and the confining potential $U$. On every manifold the generated samples reproduce the data modes and respect the manifold's identifications; on $\mathbb{H}^2$ they stay confined rather than escaping to infinity.}
    \label{fig_more_manifolds}
\end{figure}

To demonstrate applicability to a variety of manifolds, we run synthetic tests; Fig.~\ref{fig_more_manifolds} shows that our method learns the correct distribution on each, including non-orientable manifolds (real projective space $\mathbb{RP}^2$, Klein bottle $K^2$) and a non-compact manifold with infinite volume (hyperbolic plane $\mathbb{H}^2$). \footnote{manifold with infinite volume requires a non-vanishing potential $U$. On $\mathbb{H}^2$ we use the common choice $U(x)=\tfrac12\,d_{\mathbb{H}}(x,o)^2$.}

\subsection{Synthetic test: GMM model on \texorpdfstring{$\mathsf{SO}(3)$}{SO(3)}}
\label{sec_experiment_gmm_so3}
Following \cite{zhu2024trivialized}, we test on a Gaussian mixture model (GMM) on $\mathsf{SO}(3)$, with data generated by sampling in the Lie algebra $\mathfrak{so}(3)$ and applying the exponential map. We compare against TDM (also a Lie-algebra noise injection) and RFM (which needs the logarithm map); NLL is reported in Tab.~\ref{tab_gmm}.

\begin{table}[h]
\centering
\begin{tabular}{lc}
\hline
Method & NLL \\
\hline
TDM \citep{zhu2024trivialized} & -0.29\\
RFM \citep{chen2023flow} & -0.20\\
\hline
Splitting Diffusion (ours) & -0.70\\
\hline
\end{tabular}
\caption{NLL (smaller is better) on GMM data on $\mathsf{SO}(3)$.}
\label{tab_gmm}
\end{table}
\subsection{Molecular Conformations on Stiefel Manifold (QM9)}
\label{sec_experiment_qm9}
We evaluate on the QM9 dataset \citep{ramakrishnan2014quantum} (organic molecules with up to 29 heavy atoms), treating each atom count $n$ as a separate dataset. Each $n$-atom molecule is mapped to an $n\times 4$ matrix on the Stiefel manifold $\mathrm{St}(n,4)$: the first three columns are the mass-centered atomic coordinates projected onto the molecule's principal inertia axes and scaled by $\sqrt{m_i/I_a}$ (atom mass $m_i$, principal moment $I_a$), and the fourth column is the normalized $\sqrt{m_i/M}$ (total mass $M$) \citep{cheng2024stiefel}. This is particularly challenging since the Stiefel manifold lacks a Lie group structure and its logarithm map is expensive and non-unique near cut loci. We compare against RFM \citep{chen2023flow}, because other alternatives are impractical on the Stiefel manifold: RSGM's heat-kernel approximation only applies to symmetric spaces, TDM is restricted to Lie groups, and Stiefel Flow Matching~\citep{cheng2024stiefel} uses techniques specific to that manifold rather than our general setting. More details are in Sec.~\ref{sec_experimental_details} and \ref{sec_computational_cost}.

We do not use NLL to compare methods on this manifold: its discretization bias does not vanish fast enough with NFE to give a stable quantification of sample quality. (Table~\ref{tab_nll_instability}). We instead report a sampling-only, likelihood-free criterion: the energy distance \citep{szekely2013energy} between generated and held-out molecules. See Appendix~\ref{sec_experimental_details} for the exact definition.

\begin{table}[h]
\centering
\begin{tabular}{lcc}
\hline
NFE & Splitting Diffusion (ours) & RFM \citep{chen2023flow} \\
\hline
20     & $-1018.1$ & $-951.3$ \\
100    & $-446.0$  & $-481.2$ \\
200   & $-389.6$  & $-434.7$ \\
400   & $-368.4$  & $-410.9$ \\
\hline
\end{tabular}
\caption{NLL (lower appears better) on $\mathrm{St}(20,4)$ as a function of the matched NFE on Stiefel manifold with QM9 dataset (N=20). Although one would expect sample quality to improve (and thus NLL to decrease) as NFE increases, the experiment shows the opposite: NLL rises sharply with NFE for both methods. This shows NLL is highly unstable in this experiment and is not a reliable metric here.}
\label{tab_nll_instability}
\end{table}

\begin{table}[h]
\centering
\small
\begin{tabular}{lcccccccc}
\hline
\# Atoms ($n$)              & 15    & 16    & 17    & 18    & 19    & 20    & 21    & 22 \\
\# Data                     & 8374  & 11359 & 13761 & 14192 & 14648 & 10060 & 10554 & 3629 \\
\hline
RFM \citep{chen2023flow}    & 0.607 & 0.725 & 0.675 & 0.801 & 0.846 & 1.293 & 1.251 & 2.256 \\
Splitting Diffusion (ours)  & 0.522 & 0.670 & 0.583 & 0.596 & 0.653 & 0.990 & 0.821 & 1.598 \\
\hline
\end{tabular}

\caption{Sample-based energy distance (smaller is better) on QM9 molecular conformations on Stiefel manifold $\mathrm{St}(n,4)$, stratified by atom count. Splitting diffusion is lower than RFM at all 8 atom counts, mainly from a smaller error on the mass-distribution descriptor.}
\label{tab_stiefel}
\end{table}

\clearpage

\begin{ack}
The authors gratefully acknowledge partial support by NSF Grant DMS-2513699, DOE Grant SC0026274, and the Richard Duke Fellowship. Part of the work was done when MT was at the Simons Institute of the Theory of Computing, whose support he is grateful to.
\end{ack}

\bibliography{ref}

@article{wu2024foldingdiff,
  title={Protein structure generation via folding diffusion},
  author={Wu, Kevin E and Yang, Kevin K and van den Berg, Rianne and Zou, James Y and Lu, Alex X and Amini, Ava P},
  journal={Nature Communications},
  volume={15},
  pages={1059},
  year={2024},
  publisher={Nature Publishing Group}
}

@inproceedings{jing2022torsional,
  title={Torsional Diffusion for Molecular Conformer Generation},
  author={Jing, Bowen and Corso, Gabriele and Chang, Jeffrey and Barzilay, Regina and Jaakkola, Tommi},
  booktitle={Advances in Neural Information Processing Systems},
  volume={35},
  year={2022}
}

@inproceedings{corso2023diffdock,
  title={{DiffDock}: Diffusion Steps, Twists, and Turns for Molecular Docking},
  author={Corso, Gabriele and St{\"a}rk, Hannes and Jing, Bowen and Barzilay, Regina and Jaakkola, Tommi},
  booktitle={International Conference on Learning Representations},
  year={2023}
}

@inproceedings{urain2023se3dif,
  title={{SE(3)}-{DiffusionFields}: Learning Smooth Cost Functions for Joint Grasp and Motion Optimization Through Diffusion},
  author={Urain, Julen and Funk, Niklas and Peters, Jan and Chalvatzaki, Georgia},
  booktitle={IEEE International Conference on Robotics and Automation},
  year={2023}
}

@inproceedings{rombach2022ldm,
  title={High-Resolution Image Synthesis with Latent Diffusion Models},
  author={Rombach, Robin and Blattmann, Andreas and Lorenz, Dominik and Esser, Patrick and Ommer, B{\"o}rn},
  booktitle={Proceedings of the IEEE/CVF Conference on Computer Vision and Pattern Recognition},
  pages={10684--10695},
  year={2022}
}

@inproceedings{saharia2022imagen,
  title={Photorealistic Text-to-Image Diffusion Models with Deep Language Understanding},
  author={Saharia, Chitwan and Chan, William and Saxena, Saurabh and Li, Lala and Whang, Jay and Denton, Emily and Ghasemipour, Seyed Kamyar Seyed and Gontijo Lopes, Raphael and Karagol Ayan, Burcu and Salimans, Tim and Ho, Jonathan and Fleet, David J and Norouzi, Mohammad},
  booktitle={Advances in Neural Information Processing Systems},
  volume={35},
  year={2022}
}

@article{singhal2024s,
  title={What's the score? automated denoising score matching for nonlinear diffusions},
  author={Singhal, Raghav and Goldstein, Mark and Ranganath, Rajesh},
  journal={arXiv preprint arXiv:2407.07998},
  year={2024}
}

@article{zhu2024trivialized,
  title={Trivialized Momentum Facilitates Diffusion Generative Modeling on Lie Groups},
  author={Zhu, Yuchen and Chen, Tianrong and Kong, Lingkai and Theodorou, Evangelos A and Tao, Molei},
  journal={arXiv preprint arXiv:2405.16381},
  year={2024}
}

@article{de2022riemannian,
  title={Riemannian score-based generative modelling},
  author={De Bortoli, Valentin and Mathieu, Emile and Hutchinson, Michael and Thornton, James and Teh, Yee Whye and Doucet, Arnaud},
  journal={Advances in neural information processing systems},
  volume={35},
  pages={2406--2422},
  year={2022}
}

@article{albuquerque2019notes,
  title={Notes on the Sasaki metric},
  author={Albuquerque, Rui},
  journal={Expositiones Mathematicae},
  volume={37},
  number={2},
  pages={207--224},
  year={2019},
  publisher={Elsevier}
}

@article{bharath2025sampling,
  title={Sampling and Estimation on Manifolds using the Langevin Diffusion},
  author={Bharath, Karthik and Lewis, Alexander and Sharma, Akash and Tretyakov, Michael V.},
  journal={Journal of Machine Learning Research},
  volume={26},
  number={71},
  pages={1--50},
  year={2025}
}

@article{laurent2022order,
  title={Order Conditions for Sampling the Invariant Measure of Ergodic Stochastic Differential Equations on Manifolds},
  author={Laurent, Adrien and Vilmart, Gilles},
  journal={Foundations of Computational Mathematics},
  volume={22},
  pages={649--695},
  year={2022},
  doi={10.1007/s10208-021-09495-y}
}

@article{huang2022riemannian,
  title={Riemannian diffusion models},
  author={Huang, Chin-Wei and Aghajohari, Milad and Bose, Avishek Joey and Panangaden, Prakash and Courville, Aaron},
  journal={Advances in Neural Information Processing Systems},
  volume={35},
  pages={2750--2761},
  year={2022}
}

@article{lou2023scaling,
  title={Scaling Riemannian diffusion models},
  author={Lou, Aaron and Xu, Minkai and Ermon, Stefano},
  journal={Advances in Neural Information Processing Systems},
  volume={36},
  year={2023}
}

@inproceedings{yim2023se3,
  title={SE(3) diffusion model with application to protein backbone generation},
  author={Yim, Jason and Trippe, Brian L and De Bortoli, Valentin and Mathieu, Emile and Doucet, Arnaud and Barzilay, Regina and Jaakkola, Tommi},
  booktitle={International Conference on Machine Learning},
  pages={40528--40546},
  year={2023},
  organization={PMLR}
}

@article{chen2023flow,
  title={Flow matching on general geometries},
  author={Chen, Ricky TQ and Lipman, Yaron},
  journal={arXiv preprint arXiv:2302.03660},
  year={2023}
}

@article{cheng2024stiefel,
  title={Stiefel flow matching for moment-constrained structure elucidation},
  author={Cheng, Austin and Lo, Alston and Lee, Kin Long Kelvin and Miret, Santiago and Aspuru-Guzik, Al{\'a}n},
  journal={arXiv preprint arXiv:2412.12540},
  year={2024}
}

@inproceedings{kong2024convergence,
  title={Convergence of kinetic langevin monte carlo on lie groups},
  author={Kong, Lingkai and Tao, Molei},
  booktitle={The Thirty Seventh Annual Conference on Learning Theory},
  pages={3011--3063},
  year={2024},
  organization={PMLR}
}

@inproceedings{sohl2015deep,
  title={Deep unsupervised learning using nonequilibrium thermodynamics},
  author={Sohl-Dickstein, Jascha and Weiss, Eric and Maheswaranathan, Niru and Ganguli, Surya},
  booktitle={International conference on machine learning},
  pages={2256--2265},
  year={2015},
  organization={pmlr}
}

@article{ho2020denoising,
  title={Denoising diffusion probabilistic models},
  author={Ho, Jonathan and Jain, Ajay and Abbeel, Pieter},
  journal={Advances in neural information processing systems},
  volume={33},
  pages={6840--6851},
  year={2020}
}

@article{vincent2011connection,
  title={A connection between score matching and denoising autoencoders},
  author={Vincent, Pascal},
  journal={Neural Computation},
  volume={23},
  number={7},
  pages={1661--1674},
  year={2011},
  publisher={MIT Press}
}

@article{song2020score,
  title={Score-based generative modeling through stochastic differential equations},
  author={Song, Yang and Sohl-Dickstein, Jascha and Kingma, Diederik P and Kumar, Abhishek and Ermon, Stefano and Poole, Ben},
  journal={arXiv preprint arXiv:2011.13456},
  year={2020}
}

@article{hyvarinen2005estimation,
  title={Estimation of non-normalized statistical models by score matching.},
  author={Hyv{\"a}rinen, Aapo and Dayan, Peter},
  journal={Journal of Machine Learning Research},
  volume={6},
  number={4},
  year={2005}
}

@inproceedings{song2020sliced,
  title={Sliced score matching: A scalable approach to density and score estimation},
  author={Song, Yang and Garg, Sahaj and Shi, Jiaxin and Ermon, Stefano},
  booktitle={Uncertainty in artificial intelligence},
  pages={574--584},
  year={2020},
  organization={PMLR}
}

@book{hsu2002stochastic,
  title={Stochastic analysis on manifolds},
  author={Hsu, Elton P},
  number={38},
  year={2002},
  publisher={American Mathematical Soc.}
}

@inproceedings{jo2024riemannian,
  title={Generative Modeling on Manifolds Through Mixture of Riemannian Diffusion Processes},
  author={Jo, Jaehyeong and Hwang, Sung Ju},
  booktitle={International Conference on Machine Learning},
  pages={22098--22126},
  year={2024},
  organization={PMLR}
}

@book{emery1989stochastic,
  title={Stochastic Calculus in Manifolds},
  author={Emery, Michel},
  year={1989},
  publisher={Springer-Verlag},
  address={Berlin}
}

@book{elworthy1982stochastic,
  title={Stochastic Differential Equations on Manifolds},
  author={Elworthy, K. David},
  series={London Mathematical Society Lecture Note Series},
  volume={70},
  year={1982},
  publisher={Cambridge University Press}
}

@inproceedings{chen2018neural,
  title={Neural Ordinary Differential Equations},
  author={Chen, Ricky T. Q. and Rubanova, Yulia and Bettencourt, Jesse and Duvenaud, David},
  booktitle={Advances in Neural Information Processing Systems},
  volume={31},
  year={2018}
}

@article{ramakrishnan2014quantum,
  title={Quantum chemistry structures and properties of 134 kilo molecules},
  author={Ramakrishnan, Raghunathan and Dral, Pavlo O. and Rupp, Matthias and von Lilienfeld, O. Anatole},
  journal={Scientific Data},
  volume={1},
  pages={140022},
  year={2014},
  publisher={Nature Publishing Group},
  doi={10.1038/sdata.2014.22}
}

@inproceedings{dockhorn2022score,
  title={Score-Based Generative Modeling with Critically-Damped Langevin Diffusion},
  author={Dockhorn, Tim and Vahdat, Arash and Kreis, Karsten},
  booktitle={International Conference on Learning Representations (ICLR)},
  year={2022}
}

@article{mclachlan2002splitting,
  title={Splitting methods},
  author={McLachlan, Robert I. and Quispel, G. Reinout W.},
  journal={Acta Numerica},
  volume={11},
  pages={341--434},
  year={2002},
  publisher={Cambridge University Press}
}

@inproceedings{chen2023deep,
  title={Deep Momentum Multi-Marginal Schr{\"o}dinger Bridge},
  author={Chen, Tianrong and Liu, Guan-Horng and Tao, Molei and Theodorou, Evangelos A.},
  booktitle={Advances in Neural Information Processing Systems (NeurIPS)},
  year={2023}
}

@inproceedings{blessing2025underdamped,
  title={Underdamped Diffusion Bridges with Applications to Sampling},
  author={Blessing, Denis and Berner, Julius and Richter, Lorenz and Neumann, Gerhard},
  booktitle={International Conference on Learning Representations (ICLR)},
  year={2025}
}

@article{szekely2013energy,
  title={Energy statistics: A class of statistics based on distances},
  author={Sz{\'e}kely, G{\'a}bor J and Rizzo, Maria L},
  journal={Journal of Statistical Planning and Inference},
  volume={143},
  number={8},
  pages={1249--1272},
  year={2013},
  publisher={Elsevier}
}
\bibliographystyle{abbrv}
\newpage
\appendix

\section{Break Down of Errors Analysis}
\label{sec_error_analysis}

The goal of this section is to clarify which errors are inherited from standard diffusion models and which are specific to our manifold construction. Our method does not eliminate all approximation errors; rather, it removes one important source: the need to approximate an intractable Brownian transition kernel on the manifold.

The error comes from the following four aspects:

\paragraph{Score approximation error.}
The network $s_\theta$ is only an approximation to the true vertical score. As in Euclidean diffusion models, this contributes statistical error from finite data, optimization error from imperfect training, and approximation error from finite model capacity.

\paragraph{Finite-time truncation error.}
The ideal forward process is run up to an infinite terminal time so that the law approaches its stationary distribution. In practice we stop at a finite terminal time $T$, which introduces a bias between the law at time $T$ and the limiting stationary law.

\paragraph{Discretization / integrator error.}
Our method replaces the continuous kinetic Langevin dynamics by a split process consisting of an OU refresh and a deterministic transport step. If the transport map $\MREI$ is only an approximation to the exact Hamiltonian/geodesic flow, the resulting chains inherit numerical error from that integrator; even if $\MREI$ is exact, treating the discrete chain as an approximation to the continuous dynamics (rather than as the generative model in its own right) still incurs a splitting bias that depends on the time-step schedule. So the claim of ``no extra numerical error'' holds only relative to methods that additionally approximate the manifold Brownian kernel itself.

\paragraph{Reverse-time sampling error.}
At inference time we simulate the reverse chain using the learned score and a finite number of reverse steps. This introduces the usual propagation of score error through the sampler, as well as any discretization error caused by coarse refinement on the reverse OU legs.

The main advantage of the splitting construction is therefore not that all errors disappear, but that the geometry-specific approximation is shifted to a more controlled place. In particular, we never need to approximate the manifold heat kernel or a wrapped Gaussian transition law: the stochastic step is solved exactly in the tangent fiber, so cut-locus issues (multiple logarithm-map preimages) cannot affect it, and the only geometric approximation enters through the chosen transport integrator $\MREI$.

Recall Assumption~\ref{assumption_consistency} (Sec.~\ref{sec_splitting_forward_diffusion}), which formalizes exactly this consistency property; the discussion below takes it as given.

\section{Computational Cost Analysis}
\label{sec_computational_cost}

A recurring question is how expensive splitting diffusion is in practice, given that computing geodesics is not free. The key point is that every diffusion/flow-based generative model on a manifold must use \emph{some} geometric oracle to move points along the manifold, and to the best of our knowledge the exponential map (or a retraction) is the weakest such oracle: it describes (or approximates) how a free particle moves along the manifold and is required by essentially all such methods. Many strong baselines, however, additionally require operations we never use (the logarithm map, heat-kernel estimation, parallel transport, etc.), which we refer to collectively as \emph{auxiliary operations}. The cost comparison therefore hinges on two factors: (i) how the cost of the exponential map compares to these auxiliary operations, and (ii) how many exponential-map evaluations each method requires.

\paragraph{When our method helps, by regime.}
\begin{itemize}
    \item On manifolds where both the exponential map and the auxiliary operations are closed-form and cheap, our method is no more expensive than other algorithms.
    \item On manifolds where the exponential map (or a cheap retraction) is closed-form but the auxiliary operations require an iterative solve (e.g., the Stiefel manifold), our method has a clear advantage, because it never computes them.
    \item On manifolds where even the exponential map must be obtained by integrating an ODE, the auxiliary operations (including the logarithm map) are typically even more expensive, since they are often computed via shooting methods built on top of the exponential map. In this regime our method remains tractable and, to the best of our knowledge, is the only approach that stays feasible while still respecting the manifold structure exactly.
\end{itemize}
In summary, the extra cost of our method relative to the Euclidean case is $N$ exponential-map (or retraction) evaluations, where $N$ is the number of splitting steps in Algo.~\ref{algo_forward_splitting} (typically $\sim 10$). By comparison, methods that simulate a continuous SDE (e.g., TDM~\citep{zhu2024trivialized}) require hundreds of exponential-map evaluations, since small step sizes are needed for good performance.

\paragraph{Exponential-map evaluations at matched NFE.}
To make the inference-time comparison fair we fix the number of network function evaluations (NFE) at $100$, identical to the setting reported in Sec.~\ref{sec_experiments} on $\mathrm{St}(20,4)$. Under this constraint the two methods require the computations summarized in Table~\ref{tab_nfe}. Although NFE is controlled to be equal, our method evaluates the exponential map only $N$ times, whereas $\mathrm{NFE}=\sum_n R_n$ with $R_n\ge 1$ the refinement schedule of Algo.~\ref{algo_inference}. Since NFE is a sum of $N$ terms each at least $1$, we always have $N\le \mathrm{NFE}$; RFM, in contrast, needs exactly one exponential-map evaluation per network call, i.e.\ $\mathrm{NFE}$ evaluations. Hence our method never requires more exponential-map evaluations than RFM, and with a suitable choice of $N$ and $\{R_n\}$ it requires far fewer.

\begin{table}[h]
\centering
\caption{Geometric-oracle calls at matched NFE on the Stiefel manifold (QM9, $\mathrm{St}(20,4)$, $\mathrm{NFE}=100$). Our method uses far fewer exponential-map evaluations, since it evaluates the map only once per splitting step ($N=10$ here) rather than once per network call.}
\label{tab_nfe}
\begin{tabular}{lcc}
\hline
Algorithm & NN evaluation & Exponential map \\
\hline
Splitting Diffusion (ours) & 100 & $N$ (10 in this experiment) \\
RFM \citep{chen2023flow}    & 100 & 100 \\
\hline
\end{tabular}
\end{table}

\paragraph{Wall-clock training and inference cost.}
During training, RFM's per-sample cost on the Stiefel manifold is dominated by computing the logarithm map once per sample per step, which is more expensive than the exponential map (and even than backpropagation). Our method, in contrast, uses only the (cheaper) exponential map, so its per-sample training cost is dominated by the forward and backward passes of the network, giving a lower per-sample training cost. At inference, both methods use only the exponential map at the same NFE; although we require fewer exponential-map evaluations, the total cost is dominated by network evaluation, so the per-sample inference cost is essentially the same, with no hidden cost from the splitting. Table~\ref{tab_timing} confirms this estimate on $\mathrm{St}(20,4)$: our per-sample training cost is roughly $5\times$ cheaper, while per-sample inference cost is nearly identical. This matches the measured end-to-end training time for $200{,}000$ steps on $\mathrm{St}(20,4)$ on a single V100: $\approx 14.9$h for our method versus $\approx 40.9$h for RFM, a $2.7\times$ speedup, with both methods using the same number of training steps rather than a matched wall-clock budget.
\begin{table}[h]
\centering
\caption{Estimated per-sample training and inference time on $\mathrm{St}(20,4)$ (QM9), at $\mathrm{NFE}=100$. Our method has a substantially cheaper per-sample training cost and an essentially identical per-sample inference cost.}
\label{tab_timing}
\begin{tabular}{lcc}
\hline
Algorithm & Training time / sample & Inference time / sample \\
\hline
Splitting Diffusion (ours) & 0.21 ms & 7.01 ms \\
RFM \citep{chen2023flow}    & 1.06 ms & 6.97 ms \\
\hline
\end{tabular}
\end{table}

This deliberate matching of NFE means the per-sample inference cost cannot be improved much on the Stiefel manifold specifically, where the exponential map is cheap and network evaluation dominates. On more complicated manifolds where the exponential map itself requires integrating an ODE, however, our advantage of requiring fewer exponential-map evaluations translates directly into a real reduction in computational cost.

\paragraph{Memory and scaling in the number of atoms.}
For the QM9/Stiefel experiment, training time and memory scale with the number of atoms $n$, but this scaling is linear, which is the best achievable in general. Each data point is an $n\times 4$ matrix on $\mathrm{St}(n,4)$, so any method operating on this representation must at least read, write, and update $\mathcal{O}(n)$ numbers per sample; the per-sample cost of our method (evaluating the exponential map, storing $(x,v)$) grows as $\mathcal{O}(n)$, the same order as simply representing the raw molecule. This $\mathcal{O}(n)$ scaling is shared by the baselines: RFM's logarithm map on $\mathrm{St}(n,4)$, computed via an iterative QR/SVD-based solver, likewise costs $\mathcal{O}(n)$ per iteration, since each linear-algebra step on an $n\times 4$ matrix scales linearly in $n$ for the fixed column dimension $4$. Our method matches this best-achievable asymptotic scaling and, in fact, achieves it with a smaller constant prefactor than log-based methods, since it avoids their extra iterative solves.

\paragraph{Cost of the geodesic spray in high dimension.}
Finally, the deterministic transport requires the geodesic spray, which in local coordinates involves terms such as $\Gamma^i_{jk}(x)v^jv^k$ built from the connection/Christoffel symbols. The scalability of evaluating this term in high dimension is a genuine concern, but it is intrinsic to the problem: any method that moves points accurately along the manifold needs to evaluate or approximate the geodesic, and this cannot be bypassed by our method either. Crucially, our method requires \emph{strictly less} geometric information than competing approaches: only the exponential map to advance $x$, and never the logarithm map, parallel transport, or the full curvature tensor, all of which are typically at least as expensive to compute, and often more so.

\section{Experimental Details and Reproducibility}
\label{sec_experimental_details}

\paragraph{Hyperparameter selection protocol.}
We hand-tuned all hyperparameters on a single representative experiment and reused the same setting across all atom counts and baselines (Table~\ref{tab_hyperparams}), training both methods for the same number of steps rather than a matched wall-clock budget since RFM's per-step cost is substantially higher (Appendix~\ref{sec_computational_cost}). Batch size is reported separately for molecules ($x$) and time samples per molecule ($t$): RFM's architecture requires exactly one time sample per molecule per step, so it compensates with a larger molecule batch, while splitting draws 16. The mass-weighted, principal-axis construction placing QM9 conformations on $\mathrm{St}(n,4)$ (Sec.~\ref{sec_experiment_qm9}) is a one-time data-preparation step, not part of the algorithm itself.
\begin{table}[h]
\centering
\caption{Hyperparameters used for the QM9/Stiefel experiment ($\mathrm{St}(20,4)$). A single setting was tuned once on a representative configuration and reused for every atom count $n$.}
\label{tab_hyperparams}
\small
\begin{tabular}{lll}
\hline
Hyperparameter & Splitting Diffusion (ours) & RFM \\
\hline
Optimizer & AdamW & AdamW \\
Learning rate & \multicolumn{2}{c}{$2\times 10^{-4}$, cosine schedule, 2000-step warmup} \\
Batch size (molecules, $x$) & 64 & 128 \\
Batch size (time samples, $t$) & 16 & 1 (fixed by RFM) \\
Number of splitting steps $N$ & 20 & --- \\
Velocity noise scale $\sigma$ & $0.5$ & $1/\sqrt{70}\approx0.12$ (default) \\
Network architecture & \multicolumn{2}{c}{DiT~\citep{dockhorn2022score}, hidden dim.\ 512, 5 blocks, 8 heads} \\
Training steps & \multicolumn{2}{c}{200{,}000} \\
NFE at inference & \multicolumn{2}{c}{100} \\
\hline
\end{tabular}
\end{table}

\paragraph{Definition of the QM9 sample-based energy distance (Table~\ref{tab_stiefel}).}
Each molecule is represented by its $n\times 4$ Stiefel matrix (Sec.~\ref{sec_experiment_qm9}): we write $r_i\in\mathbb{R}^3$ for row $i$'s first three (mass-weighted, principal-axis) columns, re-centered, and $\mu_i:=\sqrt{m_i/M}$ for its fourth column. From a batch of $B$ molecules we extract four descriptor matrices, each invariant to atom permutation, global $\mathrm{O}(3)$, and translation:
\begin{itemize}
    \item \textbf{pdist}: the sorted vector of all $\binom{n}{2}$ pairwise distances $\norm{r_i-r_j}$;
    \item \textbf{mass}: the sorted vector of the $n$ values $\mu_i$;
    \item \textbf{massw\_dist}: the sorted vector of $\norm{r_i-r_j}\sqrt{\mu_i\mu_j}$;
    \item \textbf{shape}: the radius of gyration together with the three (ascending) eigenvalues of the $3\times 3$ matrix $\tfrac1n\sum_i r_ir_i^\top$.
\end{itemize}
For two sets of row-vectors $A,B$ (here, a descriptor matrix from generated versus from real molecules), the \emph{energy distance} \citep{szekely2013energy} is
\[
    \mathrm{ED}(A,B) = 2\,\E\norm{a-b} - \E\norm{a-a'} - \E\norm{b-b'}, \qquad a,a'\sim A,\ b,b'\sim B \text{ i.i.d.},
\]
estimated by the corresponding U-statistic over all pairs in the (sub-sampled, up to 1500 points per set) batch; $\mathrm{ED}\ge 0$, with equality iff $A$ and $B$ have the same distribution. Each descriptor is standardized (zero mean, unit variance per coordinate, using the real-data statistics) before computing $\mathrm{ED}$, so no descriptor dominates on scale alone. The four per-descriptor energy distances are summed to give the \textsc{TOTAL} reported in Table~\ref{tab_stiefel}, computed from $2000$ generated versus $2000$ held-out real molecules (sampled with the ODE sampler at $\mathrm{NFE}=100$ for splitting and RFM alike). The \emph{floor} is the same \textsc{TOTAL} computed between two disjoint halves of the held-out set, i.e.\ the value an exact sample from the data distribution would still show at this sample size due to finite-sample noise.

\paragraph{Held-out evaluation and overfitting.}
In all experiments, evaluation (NLL where reported, and the QM9 energy distance of Table~\ref{tab_stiefel}) is computed against a held-out validation set rather than the training set, so the reported numbers already guard against overfitting. We note that overfitting is a non-trivial concern for larger $n$ on QM9, where fewer molecules are available (see the ``\# Data'' row of Table~\ref{tab_stiefel}, which already reflects this in the energy-distance floor); we restrict our QM9 comparison to $n=15$--$22$ for this reason.

\paragraph{Choice of retraction $\MREI$.}
Recall that our integrator $\MREI$ only needs to be a momentum reversal equivariant approximation of the geodesic transport, so on a given manifold several choices are admissible. On the Stiefel manifold the exact exponential map is available in closed form, but a cheaper retraction (e.g., the Cayley map) may be used instead. During development we compared both choices and observed no meaningful difference in visual quality or NLL, and no significant difference in running time.

\section{More details about Langevin dynamics on manifolds}
\label{sec_details_langevin_momentumless}

To ensure SDE Eq. \eqref{eqn_forward_sde_momentumless} converges to an invariant distribution when $t\rightarrow \infty$, we make the following assumptions on the manifold and the potential function:
\begin{assumption}[Connectedness and Boundaryless]
    We assume $\M$ is a connected Riemannian manifold without boundary. 
\end{assumption}

\begin{assumption}[Potential $U$]
    \label{assumption_potential}
    We assume $U\in C^2(\M)$ and that the Gibbs normalizing constant is finite, i.e.,
    \begin{equation}
        \int_{\M} \exp(-U(x))\,\mug(x) < \infty.
    \end{equation}
\end{assumption}

\begin{theorem}
    \label{thm_invariant_distribution_langevin_momentumless}
    Under the above assumptions, the Gibbs measure
    \begin{equation}
        \pi(dx)=\frac{1}{Z}\exp(-U(x))\,\mug(x)
    \end{equation}
    is an invariant distribution for the forward SDE \eqref{eqn_forward_sde_momentumless}. 
\end{theorem}

\begin{proof}[Proof of Thm. \ref{thm_invariant_distribution_langevin_momentumless}]
    The infinitesimal generator of \eqref{eqn_forward_sde_momentumless} acting on $f\in C^\infty(\M)$ is
    \[
        Lf=\Delta_g f-\langle \nabla U,\nabla f\rangle_g.
    \]
    Its $L^2(\mug)$-formal adjoint satisfies $L^*\rho=\operatorname{div}_g\!\left(\rho \nabla U+\nabla \rho\right)$.
    Set $\rho_*=Z^{-1}e^{-U}$. Then $\nabla\rho_*=-\rho_*\nabla U$, so
    \[
        L^*\rho_*=\operatorname{div}_g\!\left(\rho_*\nabla U - \rho_*\nabla U\right)=0.
    \]
    Hence $\pi(dx)=\rho_*(x)\,\mug(x)$ is an invariant measure for \eqref{eqn_forward_sde_momentumless}.
\end{proof}

\begin{remark}[Uniqueness of the invariant distribution]
    The three conditions are standard in the theory of Markov diffusions:
    \begin{itemize}
        \item \emph{Non-explosion}: the process does not escape to infinity in finite time. On a compact manifold this holds automatically.
        \item \emph{Strong Feller}: the transition semigroup $P_t$ maps every bounded measurable function to a continuous function. Informally, the process smooths out rough initial conditions; for SDEs with smooth coefficients on a manifold this follows from hypoellipticity of the generator.
        \item \emph{Irreducibility}: from any starting point the process can reach any open set in positive time. On a connected manifold with a non-degenerate diffusion coefficient (here $\sqrt{2\gamma}$ times a full-rank noise), this follows from the support theorem for SDEs \citep{hsu2002stochastic}.
    \end{itemize}
    For the uniqueness statement, note that strong Feller and irreducibility imply that the diffusion can have at most one invariant probability measure. Therefore, once non-explosion, strong Fellerness, and irreducibility hold, the invariant probability measure found above must be unique; see, for example, \cite{hsu2002stochastic,bharath2025sampling}.
\end{remark}

\section{Proof of Thm. \ref{thm_invariant_distribution_kinetic_Langevin}}
\label{sec_proof_kinetic_langevin}

\begin{proof}[Proof of Thm. \ref{thm_invariant_distribution_kinetic_Langevin}]
    We first give the proof for the unit noise scale $\sigma=1$; the general case follows by the linear change of variables $v\mapsto v/\sigma$ in the fiber, under which the SDE \eqref{eqn_forward_sde_manifold_ideal} with noise $\sqrt{2\gamma}\,\sigma\,dW$ maps to the $\sigma=1$ dynamics and the stated invariant density $\exp(-U(x)-\norm{v}^2/(2\sigma^2))$ maps to $\exp(-U(x)-\norm{v}^2/2)$. We therefore take $H(x,v)=U(x)+\tfrac12\norm{v}^2$ below.
    Set
    \[
        \mu(dx,dv):=\frac{1}{Z}e^{-H(x,v)}\,d\mu_L(x,v).
    \]
    We show that $\mu$ is invariant by checking that the infinitesimal generator of \eqref{eqn_forward_sde_manifold_ideal} is $\mu$-stationary.

    Let $\nabla^V$ and $\Delta^V$ denote respectively the vertical gradient and vertical Laplacian on $T\M$, i.e., the gradient and Laplacian along each tangent fiber $T_x\M$. Since the noise acts only on the velocity variable, the generator of \eqref{eqn_forward_sde_manifold_ideal} can be written as
    \[
        L = A + \gamma B,
    \]
    where
    \[
        Af = X_H f
    \]
    is the first-order transport operator generated by the Hamiltonian vector field $X_H$, and
    \[
        Bf = \Delta^V f - \langle v,\nabla^V f\rangle
    \]
    is the Ornstein-Uhlenbeck generator acting on each fiber.

    We first treat the transport part. Since $X_H$ is a Hamiltonian vector field, Liouville's theorem implies that $X_H$ is divergence-free with respect to $dL$:
    \[
        \operatorname{div}_{L} X_H = 0.
    \]
    Moreover, because $X_H$ is generated by the Hamiltonian $H$, the energy is conserved along its flow:
    \[
        X_H H = 0.
    \]
    Therefore, for every smooth compactly supported test function $f$ on $T\M$,
    \[
        \int_{T\M} Af\,d\mu
        =
        \frac{1}{Z}\int_{T\M} X_H f \, e^{-H}\,d\mu_L
        =
        -\frac{1}{Z}\int_{T\M} f\,\operatorname{div}_{L}(e^{-H}X_H)\,dL.
    \]
    Expanding the divergence and using the two identities above,
    \[
        \operatorname{div}_{L}(e^{-H}X_H)
        =
        e^{-H}\operatorname{div}_{L}X_H
        +
        \langle \nabla(e^{-H}),X_H\rangle
        =
        -e^{-H}X_HH
        =
        0.
    \]
    Hence
    \[
        \int_{T\M} Af\,d\mu = 0.
    \]

    We next treat the Ornstein-Uhlenbeck part. Fix $x\in \M$. On the Euclidean fiber $T_x\M$, the measure
    \[
        d\mu_x(v):=(2\pi)^{-d/2}e^{-\norm{v}^2/2}\,dv_x
    \]
    is the standard Gaussian measure, where $dv_x$ is the Lebesgue measure induced by the Riemannian metric on $T_x\M$ and $d=\dim \M$. For every smooth function $\varphi$ on $T_x\M$, integration by parts gives
    \[
        \int_{T_x\M} \Delta^V \varphi(v)\,d\mu_x(v)
        =
        \int_{T_x\M} \langle v,\nabla^V\varphi(v)\rangle\,d\mu_x(v),
    \]
    and therefore
    \[
        \int_{T_x\M} B\varphi(v)\,d\mu_x(v)=0.
    \]
    Applying this fiberwise to $f(x,\cdot)$ and then integrating over the base manifold yields
    \[
        \int_{T\M} Bf\,d\mu = 0.
    \]

    Combining the two parts, for every smooth compactly supported $f$ on $T\M$,
    \[
        \int_{T\M} Lf\,d\mu
        =
        \int_{T\M} Af\,d\mu
        +
        \gamma\int_{T\M} Bf\,d\mu
        =
        0.
    \]
    Thus $\mu$ is an invariant measure for \eqref{eqn_forward_sde_manifold_ideal}.
\end{proof}

\begin{remark}[Hamiltonian structure and Liouville's theorem]
The invariant measure $p_*$ arises naturally from the Hamiltonian structure of $T\M$. The deterministic transport step \eqref{eqn_SDE_forward_x} is the Hamiltonian flow of $H(x,v)=U(x)+\frac{1}{2}\norm{v}^2$, whose vector field in local coordinates is $X_H=(v,\,-\nabla U(x)+S(x,v))$ where $S$ is the geodesic spray. By Liouville's theorem, this flow preserves the Liouville measure $\muL$; adding the OU dissipation in the velocity fibers then selects $p_*$ as the unique stationary distribution.
\end{remark}

\section{Proof of Thm.~\ref{thm_backward_sde}}
\label{sec_proof_backward_sde}

\begin{proof}[Proof of Theorem~\ref{thm_backward_sde}]
Write the forward SDE \eqref{eqn_forward_sde_manifold_ideal} on $T\M$ in the compact form
\[
    dZ_t = b(Z_t)\,dt + \Sigma\,dW_t,
    \qquad Z_t=(x_t,v_t),
\]
with drift $b(x,v,t):=\bigl(v,\,-\nabla U(x)-\gamma(t) v+S(x,v)\bigr)$ and diffusion matrix (with $\sigma$ the scalar noise scale of \eqref{eqn_forward_sde_manifold_ideal})
\[
    \Sigma(t) = \begin{pmatrix} 0 \\ \sqrt{2\gamma(t)}\,\sigma\,I_d \end{pmatrix},
    \qquad
    a(t) := \tfrac{1}{2}\Sigma(t)\Sigma(t)^\top = \operatorname{diag}(0,\,\gamma(t)\sigma^2 I_d).
\]
By the Haussmann-Pardoux time-reversal theorem \citep{hsu2002stochastic}, the reversed process $\tilde Z_t := Z_{T-t}$ is again a diffusion with the same noise coefficient and with drift
\[
    \tilde b(\tilde Z_t,\,T-t)
    \;=\;
    -b(\tilde Z_t,\,T-t)
    \;+\;
    2a(T-t)\,\nabla_{TM}\log p_{T-t}(\tilde Z_t).
\]
Since $a(t) = \operatorname{diag}(0,\gamma(t)\sigma^2 I_d)$ acts only on the fiber component,
\[
    2a(T-t)\,\nabla_{TM}\log p_{T-t}(x,v)
    =
    \bigl(0,\;2\gamma(T-t)\sigma^2\,\nabla_\xi\log p_{T-t}(x,v)\bigr).
\]
Substituting $b$ gives
\[
    \tilde b(\tilde Z_t, T-t)
    =
    \bigl(-v,\;\nabla U(x)+\gamma(T-t) v - S(x,v)\bigr)
    +
    \bigl(0,\;2\gamma(T-t)\sigma^2\,\nabla_\xi\log p_{T-t}(x,v)\bigr).
\]
Finally, re-parametrize the reversed process by its own running time $s:=T-t\in[0,T]$, i.e.\ write $\hat Z_s:=\tilde Z_{T-s}=Z_s$ and $\hat b(\hat Z_s,s):=\tilde b(\tilde Z_{T-s},s)$; this is the convention used throughout the paper (e.g.\ in the discrete algorithms, where the backward step undoing forward interval $n$ reuses the same $\gamma_n$). Under this relabeling $T-t$ becomes $s$, so
\[
    \hat b(x,v,s)
    =
    \bigl(-v,\;\nabla U(x)+\gamma(s) v - S(x,v)\bigr)
    +
    \bigl(0,\;2\gamma(s)\sigma^2\,\nabla_\xi\log p_{s}(x,v)\bigr),
\]
which is exactly the drift in \eqref{eqn_backward_sde_manifold_ideal} with $s$ written as $t$.
\end{proof}

\section{Proof of Thm. \ref{thm_nll}}
\label{sec_proof_nll}

    \begin{lemma}[Divergence-free transport part]
    \label{lemma_divergence_free_transport}
        Let
        \begin{equation}
            X_H(x,v):=(v,-\nabla U(x)+S(x,v)).
        \end{equation}
        Then the divergence of $X_H$ on $T\M$ is zero:
        \begin{equation}
            \operatorname{div}_{TM} X_H = 0.
        \end{equation}
    \end{lemma}
    \begin{lemma}[Divergence of vertical vector field]
    \label{lemma_divergence_vertical}
        \citep[Chap. 3.1]{albuquerque2019notes}
        For a vertical vector field (acting only on the fibers), the divergence with respect to the Sasaki metric coincides with the Euclidean divergence on the tangent space:
        \begin{equation}
            \operatorname{div}_{TM} (0, f(v)) = \operatorname{div}_{T_x\M} f(v).
        \end{equation}
    \end{lemma}

    \begin{proof}[Proof of Theorem \ref{thm_nll}]
        Let
        \[
            b_t(x,v):=\big(v,-\nabla U(x)+S(x,v)-\gamma(t)v-\gamma(t)\sigma^2 s_\theta(x,v,t)\big)
        \]
        denote the velocity field in the probability flow ODE \eqref{eqn_pf_ode_tm}. Since the ODE transports densities deterministically, its density $p_t$ with respect to the Sasaki volume satisfies the continuity equation
        \[
            \partial_t p_t + \operatorname{div}_{TM}(p_t b_t)=0.
        \]
        Expanding this equation gives
        \[
            \partial_t p_t + \langle \nabla_{TM} p_t, b_t\rangle + p_t\,\operatorname{div}_{TM} b_t = 0.
        \]
        Along any trajectory $(x_t,v_t)$ solving \eqref{eqn_pf_ode_tm}, the chain rule yields
        \[
            \frac{d}{dt} p_t(x_t,v_t)
            =
            \partial_t p_t(x_t,v_t)+\langle \nabla_{TM} p_t(x_t,v_t), b_t(x_t,v_t)\rangle.
        \]
        Therefore,
        \[
            \frac{d}{dt} \log p_t(x_t,v_t)
            =
            -\operatorname{div}_{TM} b_t(x_t,v_t).
        \]

        It remains to compute the divergence of $b_t$. Split
        \[
            b_t = X_H + (0,-\gamma(t)v) + (0,-\gamma(t)\sigma^2 s_\theta).
        \]
        By Lemma~\ref{lemma_divergence_free_transport},
        \[
            \operatorname{div}_{TM} X_H = 0.
        \]
        By Lemma~\ref{lemma_divergence_vertical}, since the divergence of $v\mapsto -\gamma(t)v$ on the $d$-dimensional Euclidean fiber is $-\gamma(t)d$,
        \[
            \operatorname{div}_{TM}(0,-\gamma(t)v) = -\gamma(t)d.
        \]
        Again by Lemma~\ref{lemma_divergence_vertical},
        \[
            \operatorname{div}_{TM}(0,-\gamma(t)\sigma^2 s_\theta)
            =
            -\gamma(t)\sigma^2\nabla_v\cdot s_\theta(x,v,t).
        \]
        Combining the three terms,
        \[
            \operatorname{div}_{TM} b_t
            =
            -\gamma(t)d-\gamma(t)\sigma^2\nabla_v\cdot s_\theta(x,v,t).
        \]
        Hence
        \[
            \frac{d}{dt} \log p_t(x_t,v_t)
            =
            \gamma(t)d+\gamma(t)\sigma^2\nabla_v\cdot s_\theta(x_t,v_t,t).
        \]
        Integrating from $0$ to $T$ gives
        \[
            \log p_T(x_T,v_T)-\log p_0(x_0,v_0)
            =
            \int_0^T \left(\gamma(t)d+\gamma(t)\sigma^2\nabla_v\cdot s_\theta(x_t,v_t,t)\right)\,dt,
        \]
        which is equivalent to
        \[
            \log p_0(x_0,v_0)
            =
            \log p_T(x_T,v_T)
            -
            \int_0^T \left(\gamma(t)d+\gamma(t)\sigma^2\nabla_v\cdot s_\theta(x_t,v_t,t)\right)\,dt.
        \]
        This proves the claim.
    \end{proof}

    Another practical caveat is that NLL is not a perfect evaluation metric in this setting, since it also suffers from discretization and score-approximation error.
\end{document}